\documentclass[pdflatex,sn-basic,Numbered]{sn-jnl}
\usepackage{graphicx}
\usepackage{multirow}
\usepackage{amsmath,amssymb,amsfonts,amsthm,mathrsfs}
\usepackage[title]{appendix}
\usepackage[table]{xcolor}
\usepackage{booktabs,array}
\usepackage{algorithm,algorithmic}
\usepackage{float}
\usepackage{rotating}
\usepackage{url}
\hypersetup{hypertexnames=false}
\newtheorem{proposition}{Proposition}

\definecolor{oursbg}{HTML}{EAF3FB}
\definecolor{oursrule}{HTML}{2A6FB0}
\newcommand{\best}[1]{\textbf{#1}}
\newcommand{\snd}[1]{\underline{#1}}
\title[DReS for Time-Series Forecasting]{DReS: Balancing Dominant and Residual Spectral Supervision for Time-Series Forecasting}
\author[1]{\fnm{Zhaotong} \sur{Meng}}\email{mengzhaotong@sxu.edu.cn}
\author[1]{\fnm{Enshuang} \sur{Wang}}\email{wangenshuang@sxu.edu.cn}
\author[2]{\fnm{Xuan} \sur{Lu}}\email{xuanlu@sxu.edu.cn}
\author*[1]{\fnm{Furong} \sur{Peng}}\email{pengfr@sxu.edu.cn}
\affil[1]{\orgdiv{Institute of Big Data Science and Industry}, \orgname{Shanxi University}, \orgaddress{\street{92 Wucheng Road}, \city{Taiyuan}, \postcode{030006}, \country{China}}}
\affil[2]{\orgdiv{School of Physics and Electronic Engineering}, \orgname{Shanxi University}, \orgaddress{\street{92 Wucheng Road}, \city{Taiyuan}, \postcode{030006}, \country{China}}}
\abstract{Accurate time-series forecasting is critical in decision-making domains that rely on high-quality predictions for long-term planning. For real sequences, the frequency spectrum often reveals a common structural imbalance: a few high-energy frequencies often capture major trends and periodic structures, while the remaining frequencies may contain weaker local variations and fine-grained predictive cues. Existing deep forecasting models, however, are still predominantly trained with point-wise losses such as Mean Squared Error (MSE), which offer no mechanism to distinguish frequencies and suffer from a \emph{dominant-gradient bias}: high-energy components can dominate optimization and leave the residual component insufficiently optimized. To address this, we propose DReS to balance \underline{\textbf{D}}ominant and \underline{\textbf{Re}}sidual \underline{\textbf{S}}pectral supervision with a frequency-aware loss function. It constructs a dominant-frequency mask based on the target spectral magnitudes and uses it to losslessly decompose both the prediction and the target into dominant and residual components. The dominant component is supervised with $L_1$ loss to bound its gradient scale, while the residual component uses MSE loss to retain sensitivity to fine details. A lightweight spectral-consistency regularizer is further introduced to stabilize global frequency alignment. As a model-agnostic loss function, DReS lowers MSE in 103 configurations and MAE in 109, with average reductions of $4.94\%$ and $4.48\%$, while enhancing low-energy residual optimization.}

\begin{document}
\maketitle

\section{Introduction}

Time-series forecasting holds significant value in decision-making domains such as economics, transportation, energy, weather, and industrial systems. Accurate long-horizon forecasts must capture both broad temporal patterns and small local changes. Recent forecasting models have improved performance through new architectures that better model long-range dependencies, periodic patterns, and interactions across variables~\cite{zhou2021informer,wu2023timesnet,zeng2023dlinear,nie2023patchtst,liu2024itransformer}. However, despite these advances in model design, most forecasting models are still trained with standard point-wise losses such as mean squared error (MSE) or mean absolute error (MAE).

\begin{figure}[!t]
    \centering
    \includegraphics[width=0.98\columnwidth]{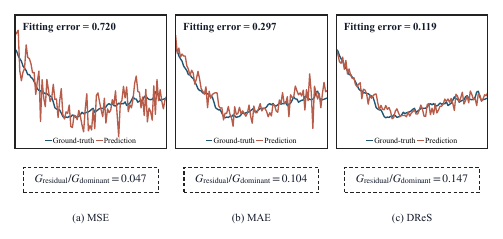}
    \caption{
\textbf{Fitting Error and Dominant–Residual Gradient Imbalance across Training Objectives.}
Using the same FreTS~\cite{yi2023frets} backbone on Exchange at horizon 720, we compare models trained with (a) MSE, (b) MAE, and (c) DReS. From MSE to MAE and DReS, the ratio $G_{\mathrm{res}}/G_{\mathrm{dom}}$ increases, while the fitting error decreases. This observation motivates DReS to rebalance supervision between dominant and residual spectral components.
}
    \label{fig:intro_real_evidence}
\end{figure}

Standard point-wise losses are simple and widely used, but they do not distinguish errors from different spectral components. In many real-world time-series, spectral energy is unevenly distributed: a small number of frequencies account for much of the total energy and often describe the main level, trend, or periodic pattern. We refer to these frequencies as the dominant component. The remaining frequencies usually have lower energy, but they may still contain local variations that matter for accurate forecasting. On ETTh1, for example, the eight largest non-DC frequency components account for about 64\% of the target spectral energy, while errors in the remaining component still make a non-negligible contribution to the overall forecasting error.

This uneven spectral structure can also lead to uneven optimization under MSE. Because the MSE gradient grows with the prediction error, components with larger errors receive stronger updates. When prediction errors are concentrated in the dominant part of the spectrum, training may focus mainly on the overall level, trend, and periodic patterns, while the residual component receives a weaker update. Figure~\ref{fig:intro_real_evidence} provides an empirical illustration using outputs from the FreTS model~\cite{yi2023frets} on Exchange with a prediction horizon of 720. Across the settings shown, a smaller residual-to-dominant gradient ratio is associated with a larger normalized residual MSE and a less accurate residual fit. Conversely, larger ratios are associated with lower residual error and closer agreement with the target. These observations suggest that the residual component may contain useful predictive information and motivate a training objective that rebalances supervision between dominant and residual spectral components.

Prior work has improved forecasting objectives through shape alignment, dependency modeling, patch-level statistics, and signal decomposition (Section~\ref{related}). These studies show that point-wise error alone may not capture all useful structure in a time-series. However, most of them define structure in the time domain or use a fixed decomposition shared across samples. Frequency-domain methods often change the forecasting model itself or apply the same loss across the spectrum. They do not directly address the setting considered here: a sample-specific split of the target spectrum followed by different supervision for the dominant and residual components.

To address this gap, we propose \textbf{DReS}, a simple and model-agnostic loss for time-series forecasting. For each sample and channel, DReS builds a top-$k$ dominant-frequency mask from the target spectral magnitudes and applies the same mask to both the prediction and the target. This produces a lossless decomposition into dominant and residual components. DReS then rebalances spectral supervision: it applies $L_1$ loss to the dominant component to limit excessive gradient growth, while using MSE on the residual component so that larger residual errors receive stronger correction. A lightweight spectral regularizer further encourages overall spectral consistency. Both component losses are computed after reconstruction in the time domain, allowing DReS to directly supervise the forecast without changing the forecasting model.

Across 120 comparable configurations spanning 5 backbones, 6 real-world datasets, and 4 horizons, DReS lowers the MSE in 103 and the MAE in 109, with average relative reductions of $4.94\%$ and $4.48\%$; e.g., on ETTh2--DLinear at horizon $96$, the MSE drops from $0.333$ to $0.296$, or about $\sim\!11.1\%$. Additional mechanism analyses under the same protocol show that DReS lowers low-energy spectral error and increases the residual-gradient share at the backbone-parameter level (Table~\ref{tab:param_grad_redistribution_backbones}).

\paragraph{Our main contributions are as follows:}
\begin{itemize}
    \item We study forecasting supervision from a frequency-domain perspective and identify uneven optimization between dominant and residual spectral components. Our empirical evidence links weaker relative gradients on the residual component to larger residual fitting errors.
    
    \item We propose \emph{DReS} that losslessly decomposes the prediction and target into dominant and residual components using a top‑$k$ strategy. The two components are supervised by $L_1$ and MSE, respectively, to rebalance their training signals. This mechanism makes DReS frequency‑aware, a property that point‑wise losses inherently lack.
    
    \item Our DReS is model-agnostic. We evaluate DReS across 120 settings involving 5 backbones, 6 datasets, and 4 prediction horizons. The results show broad forecasting gains, while ablation, spectral-error, and parameter-gradient analyses support the intended rebalancing effect.
\end{itemize}


\begin{figure}[!t]
    \centering
    \includegraphics[width=0.88\textwidth]{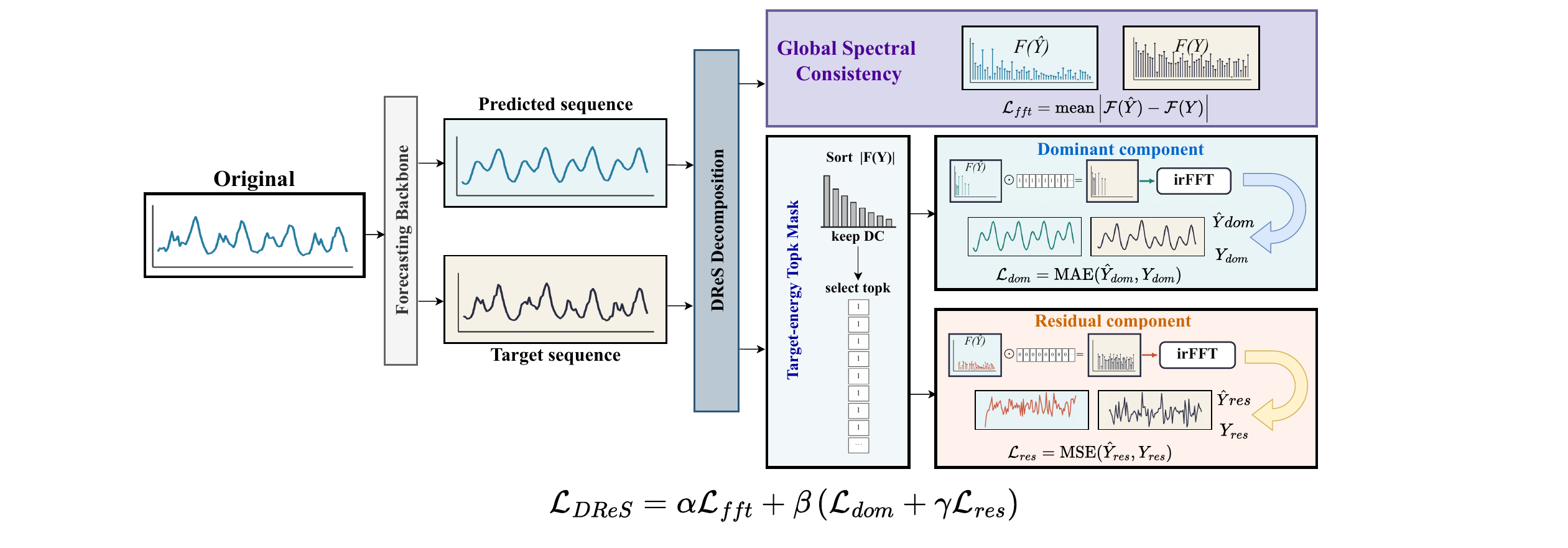}
\caption{
\textbf{Overview of DReS.}
DReS builds a top-$k$ dominant-frequency mask from the target spectrum and applies it to both the prediction and target, yielding a lossless decomposition into dominant and residual components. It uses component-specific supervision, $L_1$ for the dominant component and MSE for the residual component, together with a lightweight spectral-consistency term to rebalance training across spectral components without modifying the forecasting backbone.
}
    \label{fig:framework}
\end{figure}

\section{Related Work}\label{related}

\subsection{Time-Series Forecasting Methods}
Early statistical methods (e.g., ARIMA, ETS, VAR) offer interpretability but rely on stationarity or linearity assumptions, limiting their ability to model nonlinear, multi-period dynamics. Tree-based methods such as XGBoost and LightGBM~\cite{chen2016xgboost,ke2017lightgbm} capture some nonlinear effects through feature engineering, but they still depend on task-specific features. Deep networks have since become mainstream: CNN/RNN/MLP-type models, including TimesNet, SegRNN, DLinear, and SparseTSF~\cite{wu2023timesnet,lin2026segrnn,zeng2023dlinear,lin2024sparsetsf}, model temporal dependency via local convolution, recurrence, or linear mapping, while Transformers such as Informer, FEDformer, PatchTST, and iTransformer~\cite{zhou2021informer,zhou2022fedformer,nie2023patchtst,liu2024itransformer} capture long-range dependency through attention, patching, or channel-wise inversion. Foundation-model lines further bring LLM-style or cross-domain pre-training to time-series. Despite these diverse architectures, most models are optimized with point-wise losses such as MSE or MAE; this global supervision lets high-energy trends and dominant periodicity drive optimization while leaving low-energy fluctuations without explicit constraints.

\subsection{Loss Functions for Time-Series Forecasting}
Beyond point-wise MSE/MAE, recent structure-aware losses fall into three families. \emph{Shape-aware} losses improve overall shape consistency: DTW-based methods such as Soft-DTW and DILATE~\cite{cuturi2017softdtw,leguen2019dilate} align sequences under temporal shifts or local deformations, and TILDE-Q~\cite{lee2022tildeq} adds transformation invariance to amplitude, phase, and scale. These methods focus on whole-curve shape, and some incur high alignment cost. \emph{Dependency} losses target intra-window correlation and periodicity: FreDF~\cite{wang2025fredf} learns and predicts in the frequency domain to avoid modeling complex label dependencies, and PSLoss~\cite{kudrat2025psloss} injects patch-level statistics for finer-grained supervision. \emph{Decomposition-based} losses separate structure first: DBLoss~\cite{qiu2025dbloss} uses an exponential moving average to split each sequence into trend and seasonal terms and supervises them separately, showing that targeted supervision on distinct components helps capture trends and periodicity. Unlike DBLoss's trend--season decomposition, DReS partitions each sample by target spectral energy and supervises the reconstructed dominant and residual components in the time domain, using separate losses to limit dominant-gradient concentration while retaining sensitivity to residual errors.

\subsection{Frequency-Domain Modeling and Supervision}
The frequency domain exposes global periodicity and energy distribution, making it a natural space for diagnosing whether supervision is concentrated on only a few dominant components. FEDformer~\cite{zhou2022fedformer} uses transforms for efficient attention approximation, FITS~\cite{xu2024fits} predicts via frequency-domain interpolation emphasizing low frequencies, and FreTS~\cite{yi2023frets} combines global frequency modeling with MLP efficiency. Existing frequency-domain methods, however, often take one of two paths: they either treat all frequencies uniformly, or they emphasize the dominant component while weakening the residual component. The latter helps fit trends but can weaken local fluctuations. Some work tackles per-band learning imbalance at the \emph{network-architecture} level, such as Fredformer's band-level modeling~\cite{piao2024fredformer}, but such designs are backbone-specific and do not address the supervision divergence between the dominant and residual components. In contrast, DReS operates at the \emph{loss-function} level: it uses per-sample spectral energy, rather than fixed frequency indices, to split the target and prediction into dominant and residual components, reconstructs both components in the time domain, and applies differentiated losses to directly supervise forecasting errors without changing the backbone.

\section{Method}

DReS replaces point-wise supervision with \emph{frequency-guided component-level supervision} without changing the backbone. Its pipeline has two steps: an energy-adaptive spectral partition (Section~\ref{subsec:problem}) and separate time-domain losses for the reconstructed dominant and residual components (Section~\ref{subsec:topk}).

\subsection{Problem Setting}\label{subsec:problem}
Let the batch targets and predictions be
\begin{equation}
\mathbf{y},\hat{\mathbf{y}}\in\mathbb{R}^{B\times L\times C},
\end{equation}
where $B$ is the batch size, $L$ is the prediction horizon, and $C$ is the number of channels. Standard training minimizes
\begin{equation}
\mathcal{L}_{\mathrm{MSE}} = \tfrac{1}{BLC}\,\|\hat{\mathbf{y}}-\mathbf{y}\|_2^2,
\end{equation}
treating all time-domain deviations uniformly. This motivates a frequency-domain formulation: the imbalance is not primarily a temporal-location issue, but a component-level supervision issue induced by uneven spectral energy. Because the spectrum of $\mathbf{y}$ is typically imbalanced---a few dominant frequencies carry most of the energy---the dominant component dominates the gradient, leaving the residual component under-supervised.

\paragraph{Frequency-domain convention.}
All operations act on the length-$L$ prediction horizon using the unitary Discrete Fourier Transform (DFT), implemented with real-input Fast Fourier Transform (rFFT) and its inverse (irFFT) under $\texttt{norm}=\texttt{ortho}$, without windowing or zero padding~\cite{cooley1965algorithm}. Since the input sequence is real-valued, its DFT spectrum is conjugate-symmetric; therefore, rFFT keeps only the non-negative \emph{half-spectrum} of length $K=\lfloor L/2\rfloor+1$. We write
\begin{equation}
\Phi=\operatorname{rFFT}:\mathbb{R}^{L}\to\mathbb{C}^{K},
\qquad
\Psi=\operatorname{irFFT},
\end{equation}
with $\Psi\circ\Phi$ equal to the identity map on real signals. Applying $\Phi$ per sample and channel gives
\begin{equation}
\hat{\mathbf{X}}=\operatorname{rFFT}(\hat{\mathbf{y}}),
\qquad
\mathbf{X}=\operatorname{rFFT}(\mathbf{y}),
\end{equation}
where $\hat{\mathbf{X}},\mathbf{X}\in\mathbb{C}^{B\times K\times C}$. Below we write a single-channel spectrum as $\mathbf{X}\in\mathbb{C}^{K}$, and the multichannel case follows independently per channel.

\subsection{Dominant and Residual Component Supervision}\label{subsec:topk}
This step partitions the spectrum \emph{by energy} and applies \emph{differentiated} supervision. The partition identifies structure in the frequency domain, while the loss supervises the reconstructed components in the time domain to constrain the final prediction error directly.

\paragraph{Spectral partitioning.}
For each sample and channel we select the $k$ largest frequency indices by the magnitude $|\mathbf{X}|$ of the \emph{target} half-spectrum, giving a mask $\mathbf{M}_{\mathrm{dom}}\in\{0,1\}^{K}$ with complement $\mathbf{M}_{\mathrm{res}}=\mathbf{1}-\mathbf{M}_{\mathrm{dom}}$. The mask is computed independently per sample and channel along the frequency dimension and is determined by the target and therefore not differentiated. We use the target rather than the prediction to determine the mask because the target provides a stable noise-free reference that identifies the target spectral structure; a prediction-derived mask would couple the partition to the model's current quality and introduce an additional source of gradient variation. The main experiment uses $k=8$ per channel; when DC retention is on, the DC index is forced into the dominant set and counts as one slot. The DC (zero-frequency average-level) component captures the window-level average; we retain it in the dominant set by default because the overall level is a stable predictable structure, especially under long horizons where the average level carries information distinct from the periodic fluctuations.

Zeroing the two half-spectra and inverse-transforming yields two complementary real-valued views. The two time-domain splitting operators are defined as
\begin{align}
P_{\mathrm{dom}}(\mathbf{z})
&\triangleq
\operatorname{irFFT}\!\left(
\mathbf{M}_{\mathrm{dom}}\odot\operatorname{rFFT}(\mathbf{z})
\right),\\
P_{\mathrm{res}}(\mathbf{z})
&\triangleq
\operatorname{irFFT}\!\left(
\mathbf{M}_{\mathrm{res}}\odot\operatorname{rFFT}(\mathbf{z})
\right).
\end{align}
This gives
\begin{equation}
\hat{\mathbf{y}}_{\mathrm{dom}}=P_{\mathrm{dom}}(\hat{\mathbf{y}}),
\qquad
\hat{\mathbf{y}}_{\mathrm{res}}=P_{\mathrm{res}}(\hat{\mathbf{y}}),
\end{equation}
and analogously for $\mathbf{y}$. Since $\mathbf{M}_{\mathrm{dom}}+\mathbf{M}_{\mathrm{res}}=\mathbf{1}$ and $\Psi\circ\Phi$ is the identity map for real signals (Proposition~\ref{prop:completeness}),
\begin{equation}
\begin{aligned}
P_{\mathrm{dom}}(\mathbf{z})+P_{\mathrm{res}}(\mathbf{z})
&=\operatorname{irFFT}\!\left(\operatorname{rFFT}(\mathbf{z})\right)\\
&=\mathbf{z},
\end{aligned}
\end{equation}
so $P_{\mathrm{dom}}+P_{\mathrm{res}}$ is the identity map: the two components jointly cover the \emph{entire} signal---DReS assigns each component to one of two supervision types rather than discarding any information. This lossless splitting is fundamentally different from frequency filtering or band selection.

\paragraph{Differentiated supervision.}
We apply $L_1$ to the dominant component, MSE to the residual component, and a global spectral $L_1$ to align the overall spectrum. The loss is
\begin{align}
\mathcal{L}_{\mathrm{fft}}
&= \tfrac{1}{BKC}
\sum_{b,j,c}\bigl|\hat{X}_{b,j,c}-X_{b,j,c}\bigr|,\\
\mathcal{L}_{\mathrm{dom}}
&= \tfrac{1}{BLC}
\bigl\|\hat{\mathbf{y}}_{\mathrm{dom}}-\mathbf{y}_{\mathrm{dom}}\bigr\|_{1},\\
\mathcal{L}_{\mathrm{res}}
&= \tfrac{1}{BLC}
\bigl\|\hat{\mathbf{y}}_{\mathrm{res}}-\mathbf{y}_{\mathrm{res}}\bigr\|_{2}^{2},\\
\mathcal{L}_{\mathrm{DReS}}
&= \alpha\,\mathcal{L}_{\mathrm{fft}}
+ \beta\,\bigl(
\mathcal{L}_{\mathrm{dom}}
+ \gamma\,\mathcal{L}_{\mathrm{res}}
\bigr),
\end{align}
$\mathcal{L}_{\mathrm{fft}}$ is averaged over the half-spectrum length $K$, while $\mathcal{L}_{\mathrm{dom}}$ and $\mathcal{L}_{\mathrm{res}}$ are averaged over the reconstructed time-domain horizon length $L$; all three also average over batch size $B$ and channel count $C$. The dominant component uses $L_1$ to clamp the gradient (Proposition~\ref{prop:l1top}), preventing the dominant component from monopolizing optimization; the residual component uses MSE to retain sensitivity to small deviations. $\mathcal{L}_{\mathrm{fft}}$ is a lightweight spectral regularizer with limited impact, as further examined in the appendix. The mask source is target-guided by default (Table~\ref{tab:e3_strategy_multi}).

\begin{sidewaystable}[p]
\centering
\caption{Same-protocol forecasting results for standard MSE training and DReS across datasets, horizons, and backbones. We report test MSE and MAE for each comparable cell. Within each dataset--horizon--backbone--metric pair, the lower value is shown in \textbf{bold}; ``--'' denotes an unfinished or unavailable experiment.}
\label{tab:timexer_ori_freqloss}
\setlength{\tabcolsep}{0.78pt}
\renewcommand{\arraystretch}{0.82}
\scriptsize
\begin{tabular}{cc|cccc|cccc|cccc|cccc|cccc}
\toprule
\multirow{3}{*}{Dataset} & \multirow{3}{*}{Horizon}
& \multicolumn{4}{c|}{iTransformer}
& \multicolumn{4}{c|}{PatchTST}
& \multicolumn{4}{c|}{DLinear}
& \multicolumn{4}{c|}{FreTS}
& \multicolumn{4}{c}{TimesNet} \\
\cmidrule(lr){3-6}\cmidrule(lr){7-10}\cmidrule(lr){11-14}\cmidrule(lr){15-18}\cmidrule(lr){19-22}
& & \multicolumn{2}{c}{MSE loss} & \multicolumn{2}{c}{DReS} & \multicolumn{2}{c}{MSE loss} & \multicolumn{2}{c}{DReS} & \multicolumn{2}{c}{MSE loss} & \multicolumn{2}{c}{DReS} & \multicolumn{2}{c}{MSE loss} & \multicolumn{2}{c}{DReS} & \multicolumn{2}{c}{MSE loss} & \multicolumn{2}{c}{DReS}  \\
& & MSE & MAE & MSE & MAE & MSE & MAE & MSE & MAE & MSE & MAE & MSE & MAE & MSE & MAE & MSE & MAE & MSE & MAE & MSE & MAE  \\
\midrule
\multirow{5}{*}{\rotatebox{90}{Weather}} & 96 & 0.174 & 0.214 & \textbf{0.166} & \textbf{0.200} & 0.177 & 0.218 & \textbf{0.175} & \textbf{0.213} & \textbf{0.196} & 0.255 & 0.199 & \textbf{0.236} & 0.173 & 0.229 & \textbf{0.172} & \textbf{0.215} & 0.172 & 0.220 & \textbf{0.169} & \textbf{0.214} \\
 & 192 & 0.221 & 0.254 & \textbf{0.217} & \textbf{0.250} & \textbf{0.225} & 0.259 & \textbf{0.225} & \textbf{0.257} & 0.237 & 0.296 & \textbf{0.233} & \textbf{0.272} & 0.213 & 0.267 & \textbf{0.211} & \textbf{0.255} & \textbf{0.219} & 0.261 & \textbf{0.219} & \textbf{0.255} \\
 & 336 & 0.278 & 0.296 & \textbf{0.277} & \textbf{0.294} & \textbf{0.278} & \textbf{0.297} & 0.280 & \textbf{0.297} & 0.283 & 0.335 & \textbf{0.277} & \textbf{0.311} & 0.263 & 0.305 & \textbf{0.260} & \textbf{0.294} & 0.280 & 0.306 & \textbf{0.278} & \textbf{0.297} \\
 & 720 & 0.358 & 0.349 & \textbf{0.354} & \textbf{0.347} & \textbf{0.354} & 0.348 & \textbf{0.354} & \textbf{0.345} & 0.345 & 0.381 & \textbf{0.337} & \textbf{0.362} & 0.334 & 0.356 & \textbf{0.330} & \textbf{0.342} & 0.365 & 0.359 & \textbf{0.352} & \textbf{0.347} \\
 & Avg & 0.258 & 0.278 & \textbf{0.254} & \textbf{0.273} & \textbf{0.259} & 0.281 & \textbf{0.259} & \textbf{0.278} & 0.265 & 0.317 & \textbf{0.262} & \textbf{0.295} & 0.246 & 0.289 & \textbf{0.243} & \textbf{0.277} & 0.259 & 0.287 & \textbf{0.255} & \textbf{0.278} \\
\midrule
\multirow{5}{*}{\rotatebox{90}{ETTh1}} & 96 & 0.386 & 0.405 & \textbf{0.380} & \textbf{0.399} & 0.414 & 0.419 & \textbf{0.386} & \textbf{0.393} & 0.386 & 0.400 & \textbf{0.380} & \textbf{0.391} & 0.394 & 0.406 & \textbf{0.382} & \textbf{0.396} & \textbf{0.384} & \textbf{0.402} & 0.394 & 0.410 \\
 & 192 & 0.441 & 0.436 & \textbf{0.430} & \textbf{0.425} & 0.460 & 0.445 & \textbf{0.430} & \textbf{0.422} & \textbf{0.437} & \textbf{0.432} & 0.440 & 0.434 & 0.451 & 0.441 & \textbf{0.436} & \textbf{0.428} & \textbf{0.436} & \textbf{0.429} & 0.437 & 0.440 \\
 & 336 & 0.487 & 0.458 & \textbf{0.471} & \textbf{0.445} & 0.501 & 0.466 & \textbf{0.461} & \textbf{0.441} & 0.481 & 0.459 & \textbf{0.473} & \textbf{0.448} & 0.506 & 0.470 & \textbf{0.479} & \textbf{0.451} & 0.491 & 0.469 & \textbf{0.469} & \textbf{0.460} \\
 & 720 & 0.503 & 0.491 & \textbf{0.476} & \textbf{0.472} & 0.500 & 0.488 & \textbf{0.450} & \textbf{0.462} & 0.519 & 0.516 & \textbf{0.486} & \textbf{0.487} & 0.611 & 0.566 & \textbf{0.521} & \textbf{0.509} & 0.521 & 0.500 & \textbf{0.510} & \textbf{0.493} \\
 & Avg & 0.454 & 0.448 & \textbf{0.439} & \textbf{0.435} & 0.469 & 0.455 & \textbf{0.432} & \textbf{0.430} & 0.456 & 0.452 & \textbf{0.445} & \textbf{0.440} & 0.491 & 0.471 & \textbf{0.455} & \textbf{0.446} & 0.458 & \textbf{0.450} & \textbf{0.453} & 0.451 \\
\midrule
\multirow{5}{*}{\rotatebox{90}{ETTh2}} & 96 & 0.297 & 0.349 & \textbf{0.296} & \textbf{0.341} & 0.302 & 0.348 & \textbf{0.282} & \textbf{0.332} & 0.333 & 0.387 & \textbf{0.296} & \textbf{0.347} & 0.318 & 0.373 & \textbf{0.301} & \textbf{0.351} & 0.340 & 0.374 & \textbf{0.309} & \textbf{0.351} \\
 & 192 & 0.380 & 0.400 & \textbf{0.364} & \textbf{0.386} & 0.388 & 0.400 & \textbf{0.364} & \textbf{0.385} & 0.477 & 0.476 & \textbf{0.384} & \textbf{0.405} & 0.459 & 0.457 & \textbf{0.383} & \textbf{0.404} & 0.402 & 0.414 & \textbf{0.390} & \textbf{0.398} \\
 & 336 & 0.428 & 0.432 & \textbf{0.404} & \textbf{0.419} & 0.426 & 0.433 & \textbf{0.405} & \textbf{0.419} & 0.594 & 0.541 & \textbf{0.443} & \textbf{0.450} & 0.522 & 0.504 & \textbf{0.431} & \textbf{0.442} & 0.452 & 0.452 & \textbf{0.436} & \textbf{0.432} \\
 & 720 & 0.427 & 0.445 & \textbf{0.416} & \textbf{0.437} & 0.431 & 0.446 & \textbf{0.414} & \textbf{0.436} & 0.803 & 0.657 & \textbf{0.540} & \textbf{0.519} & 0.841 & 0.665 & \textbf{0.567} & \textbf{0.531} & 0.462 & 0.468 & \textbf{0.424} & \textbf{0.437} \\
 & Avg & 0.383 & 0.407 & \textbf{0.370} & \textbf{0.396} & 0.387 & 0.407 & \textbf{0.366} & \textbf{0.393} & 0.552 & 0.515 & \textbf{0.416} & \textbf{0.430} & 0.535 & 0.500 & \textbf{0.421} & \textbf{0.432} & 0.414 & 0.427 & \textbf{0.390} & \textbf{0.405} \\
\midrule
\multirow{5}{*}{\rotatebox{90}{ETTm1}} & 96 & 0.334 & 0.368 & \textbf{0.322} & \textbf{0.354} & 0.329 & 0.367 & \textbf{0.327} & \textbf{0.354} & 0.345 & 0.372 & \textbf{0.335} & \textbf{0.358} & 0.342 & 0.376 & \textbf{0.327} & \textbf{0.357} & 0.338 & 0.375 & \textbf{0.334} & \textbf{0.368} \\
 & 192 & 0.387 & 0.391 & \textbf{0.371} & \textbf{0.383} & \textbf{0.367} & \textbf{0.385} & 0.379 & 0.388 & 0.380 & 0.389 & \textbf{0.377} & \textbf{0.382} & 0.385 & 0.402 & \textbf{0.374} & \textbf{0.386} & \textbf{0.374} & \textbf{0.387} & 0.383 & 0.398 \\
 & 336 & 0.426 & 0.420 & \textbf{0.407} & \textbf{0.408} & 0.399 & 0.410 & \textbf{0.398} & \textbf{0.403} & 0.413 & 0.413 & \textbf{0.410} & \textbf{0.406} & 0.420 & 0.425 & \textbf{0.410} & \textbf{0.412} & 0.410 & \textbf{0.411} & \textbf{0.401} & \textbf{0.411} \\
 & 720 & 0.491 & 0.459 & \textbf{0.473} & \textbf{0.445} & \textbf{0.454} & \textbf{0.439} & 0.461 & 0.444 & 0.474 & 0.453 & \textbf{0.469} & \textbf{0.441} & 0.510 & 0.486 & \textbf{0.468} & \textbf{0.443} & 0.478 & 0.450 & \textbf{0.464} & \textbf{0.443} \\
 & Avg & 0.410 & 0.410 & \textbf{0.393} & \textbf{0.398} & \textbf{0.387} & 0.400 & 0.391 & \textbf{0.397} & 0.403 & 0.407 & \textbf{0.398} & \textbf{0.397} & 0.414 & 0.422 & \textbf{0.395} & \textbf{0.400} & 0.400 & 0.406 & \textbf{0.396} & \textbf{0.405} \\
\midrule
\multirow{5}{*}{\rotatebox{90}{ETTm2}} & 96 & 0.180 & 0.264 & \textbf{0.174} & \textbf{0.252} & 0.175 & 0.259 & \textbf{0.174} & \textbf{0.252} & 0.193 & 0.292 & \textbf{0.181} & \textbf{0.259} & 0.188 & 0.277 & \textbf{0.178} & \textbf{0.260} & 0.187 & 0.267 & \textbf{0.185} & \textbf{0.260} \\
 & 192 & 0.250 & 0.309 & \textbf{0.242} & \textbf{0.298} & \textbf{0.241} & 0.302 & \textbf{0.241} & \textbf{0.298} & 0.284 & 0.362 & \textbf{0.245} & \textbf{0.304} & 0.264 & 0.333 & \textbf{0.250} & \textbf{0.309} & 0.249 & 0.309 & \textbf{0.247} & \textbf{0.300} \\
 & 336 & 0.311 & 0.348 & \textbf{0.304} & \textbf{0.338} & 0.305 & 0.343 & \textbf{0.302} & \textbf{0.338} & 0.369 & 0.427 & \textbf{0.307} & \textbf{0.352} & 0.379 & 0.404 & \textbf{0.324} & \textbf{0.357} & 0.321 & 0.351 & \textbf{0.315} & \textbf{0.341} \\
 & 720 & 0.412 & 0.407 & \textbf{0.400} & \textbf{0.394} & \textbf{0.402} & 0.400 & 0.403 & \textbf{0.397} & 0.554 & 0.522 & \textbf{0.414} & \textbf{0.425} & 0.470 & 0.458 & \textbf{0.427} & \textbf{0.426} & \textbf{0.408} & 0.403 & 0.413 & \textbf{0.399} \\
 & Avg & 0.288 & 0.332 & \textbf{0.280} & \textbf{0.321} & 0.281 & 0.326 & \textbf{0.280} & \textbf{0.321} & 0.350 & 0.401 & \textbf{0.287} & \textbf{0.335} & 0.325 & 0.368 & \textbf{0.295} & \textbf{0.338} & 0.291 & 0.333 & \textbf{0.290} & \textbf{0.325} \\
\midrule
\multirow{5}{*}{\rotatebox{90}{Exchange}} & 96 & 0.086 & 0.206 & \textbf{0.084} & \textbf{0.203} & 0.091 & 0.209 & \textbf{0.089} & \textbf{0.207} & \textbf{0.081} & \textbf{0.202} & 0.086 & 0.206 & 0.093 & 0.222 & \textbf{0.087} & \textbf{0.212} & 0.107 & 0.234 & \textbf{0.102} & \textbf{0.230} \\
 & 192 & 0.180 & 0.303 & \textbf{0.178} & \textbf{0.301} & \textbf{0.180} & 0.302 & \textbf{0.180} & \textbf{0.301} & 0.170 & 0.303 & \textbf{0.154} & \textbf{0.285} & 0.256 & 0.379 & \textbf{0.168} & \textbf{0.303} & 0.226 & 0.344 & \textbf{0.200} & \textbf{0.320} \\
 & 336 & 0.337 & \textbf{0.420} & \textbf{0.336} & \textbf{0.420} & \textbf{0.340} & \textbf{0.422} & 0.344 & 0.423 & 0.270 & 0.392 & \textbf{0.255} & \textbf{0.377} & 0.451 & 0.498 & \textbf{0.390} & \textbf{0.454} & 0.367 & 0.448 & \textbf{0.356} & \textbf{0.434} \\
 & 720 & 0.859 & 0.700 & \textbf{0.780} & \textbf{0.667} & 0.891 & 0.715 & \textbf{0.846} & \textbf{0.695} & 0.631 & 0.633 & \textbf{0.568} & \textbf{0.578} & 1.025 & 0.751 & \textbf{0.990} & \textbf{0.722} & 0.964 & 0.746 & \textbf{0.958} & \textbf{0.742} \\
 & Avg & 0.366 & 0.407 & \textbf{0.345} & \textbf{0.398} & 0.376 & 0.412 & \textbf{0.365} & \textbf{0.407} & 0.288 & 0.383 & \textbf{0.266} & \textbf{0.362} & 0.456 & 0.463 & \textbf{0.409} & \textbf{0.423} & 0.416 & 0.443 & \textbf{0.404} & \textbf{0.432} \\
\bottomrule
\end{tabular}
\end{sidewaystable}

\subsection{Theoretical Properties}\label{sec:freqloss_theory}
This subsection formalizes two aspects of the loss design: the spectral split preserves the full signal, and dominant-component $L_1$ supervision controls the gradient scale. The results are stated for one channel; the multichannel case follows independently per channel.

\begin{proposition}[Lossless Splitting]
\label{prop:completeness}
With complementary masks fixed relative to the prediction,
\begin{equation}
P_{\mathrm{dom}}+P_{\mathrm{res}}=\text{identity map on }\mathbb{R}^{L},
\end{equation}
so the dominant and residual components assign supervision to the full signal without discarding any component.
\end{proposition}
\begin{proof}[Proof sketch]
Let $\mathbf{x}=\Phi(\mathbf{z})$. With $\mathbf{M}_{\mathrm{dom}}+\mathbf{M}_{\mathrm{res}}=\mathbf{1}$,
\begin{equation}
\begin{aligned}
\;&P_{\mathrm{dom}}(\mathbf{z})+P_{\mathrm{res}}(\mathbf{z})\\
=\;&\Psi(\mathbf{M}_{\mathrm{dom}}\odot\mathbf{x})
+\Psi(\mathbf{M}_{\mathrm{res}}\odot\mathbf{x})\\
=\;&\Psi\!\left((\mathbf{M}_{\mathrm{dom}}+\mathbf{M}_{\mathrm{res}})
\odot\mathbf{x}\right)\\
=\;&\Psi(\mathbf{x})=\mathbf{z}.
\end{aligned}
\end{equation}
Moreover, each binary half-spectrum mask can be lifted to a real conjugate-symmetric full-spectrum mask $\tilde{\mathbf{M}}_s$. With the unitary DFT matrix $\mathbf{U}$, the corresponding operator has the form
\begin{equation}
P_s
=\mathbf{U}^{\mathrm{H}}
\operatorname{diag}(\tilde{\mathbf{M}}_s)
\mathbf{U}.
\end{equation}
Since $\tilde{\mathbf{M}}_s^2=\tilde{\mathbf{M}}_s$ and the diagonal mask is Hermitian, $P_s$ is an orthogonal projection on real signals. Thus, the two projected ranges are complementary.
\end{proof}

This property justifies using two supervised components rather than a frequency filter: the decomposition changes how errors are supervised, but it does not remove any part of the target signal.

Because top-$k$ is selected by magnitude rather than frequency index, this split is not low-pass filtering: a high-frequency narrowband component can enter the dominant component.

\begin{proposition}[Clamping of the Dominant-Component Gradient by $L_1$]
\label{prop:l1top}
Let $\mathbf{r}=\hat{\mathbf{y}}-\mathbf{y}$. The dominant-component $L_1$ term has subgradient $P_{\mathrm{dom}}\operatorname{sign}(P_{\mathrm{dom}}\mathbf{r})$, whose norm satisfies
\begin{equation}
\bigl\|P_{\mathrm{dom}}\,\operatorname{sign}(P_{\mathrm{dom}}\mathbf{r})\bigr\|_{2}\le\sqrt{L},
\end{equation}
independent of $\|P_{\mathrm{dom}}\mathbf{r}\|$. In contrast, MSE on the dominant component gives a gradient proportional to $P_{\mathrm{dom}}\mathbf{r}$ and therefore grows with the dominant-component error magnitude.
\end{proposition}
\begin{proof}[Proof sketch]
Using the convention $\operatorname{sign}(0)=0$, the chain rule gives
\begin{equation}
\nabla_{\hat{\mathbf{y}}}\|P_{\mathrm{dom}}\mathbf{r}\|_1
=P_{\mathrm{dom}}\operatorname{sign}(P_{\mathrm{dom}}\mathbf{r}).
\end{equation}
Because $P_{\mathrm{dom}}$ is an orthogonal projection, its operator norm is one. Hence
\begin{equation}
\bigl\|P_{\mathrm{dom}}\operatorname{sign}(P_{\mathrm{dom}}\mathbf{r})\bigr\|_2
\le
\|\operatorname{sign}(P_{\mathrm{dom}}\mathbf{r})\|_2
\le \sqrt{L},
\end{equation}
which gives the stated bound.
\end{proof}

This bound explains why DReS applies $L_1$ to the dominant component: it prevents large dominant-component errors from producing unbounded gradient growth, leaving the residual component with a clearer optimization signal.

More generally, for complementary projections $P_i$ with component losses $\|P_i\mathbf{r}\|_{p_i}^{p_i}$, the gradient magnitude scales with the component error as $\|P_i\mathbf{r}\|^{p_i-1}$ up to constants. Choosing a smaller exponent for the dominant component than for the residual component reduces the dominant component's growth rate relative to the residual component. DReS instantiates this principle with $p_{\mathrm{dom}}=1$ and $p_{\mathrm{res}}=2$, so the dominant component is prevented from monopolizing the update while residual-component errors still receive a magnitude-sensitive signal. The mechanism is supported empirically in Section~\ref{subsec:mech} and in the appendix.

\section{Experiments}

\subsection{Experimental Setup}
\paragraph{Datasets.}
We evaluate DReS on 6 real-world multivariate time-series datasets: ETTh1, ETTh2, ETTm1, ETTm2, Weather, and Exchange. Horizons are $\{96,192,336,720\}$.

\paragraph{Backbones.}
We evaluate 5 backbones---iTransformer, PatchTST, DLinear, FreTS, and TimesNet---following each backbone's original settings and tuning only DReS's own parameters.

\paragraph{Implementation details.}\label{sec:impl}
DReS uses $\alpha=\beta=\gamma=1$ with DC retention enabled, and a single shared $k=8$, whose stability is confirmed by the sensitivity analysis in Figure~\ref{fig:e6_topk_sensitivity}. All hyperparameters follow each backbone's original configuration.

\paragraph{Preprocessing and spectral convention.}
We follow the standard normalization protocol for long-term forecasting: each variable is standardized using the mean and standard deviation computed from the training split, and the same statistics are reused for the validation and test splits. Before applying the FFT, we do not perform an additional per-window mean removal. Therefore, the DC component represents the residual window-level offset after standardization rather than the raw-series mean. Our experiments explicitly control whether the DC bin is retained in the dominant top-$k$ frequency set. The conclusions about DC retention and $k$-sensitivity should be interpreted under this preprocessing convention; changing the normalization scheme or applying per-window demeaning may alter the optimal DC treatment and the preferred value of $k$.

\paragraph{Evaluation metrics.}
The main experiment uses MSE and MAE; the mechanism experiments additionally report the residual-to-dominant gradient ratio, residual-component parameter-gradient share, the reconstruction error of the two components, and the low-energy and high-energy spectral errors.

\paragraph{Computing infrastructure.}
All experiments were conducted on a single NVIDIA GeForce RTX 4070 Laptop GPU (8 GB) with CUDA 12.1, PyTorch 2.3.1, and Python 3.9.21.

\subsection{Main Results and Backbone Generalization}
\paragraph{Main performance comparison.}
We compare DReS with standard MSE training over 6 datasets (ETTh1, ETTh2, ETTm1, ETTm2, Weather, and Exchange), 5 backbones, and 4 prediction horizons. Table~\ref{tab:timexer_ori_freqloss} reports 120 comparable configurations DReS lowers MSE in \best{103} configurations and MAE in \best{109}, improving both metrics in \best{101} configurations; the average relative reductions are \best{4.94\%} for MSE and \best{4.48\%} for MAE.

\begin{figure}[!b]
    \centering
    \includegraphics[width=\columnwidth]{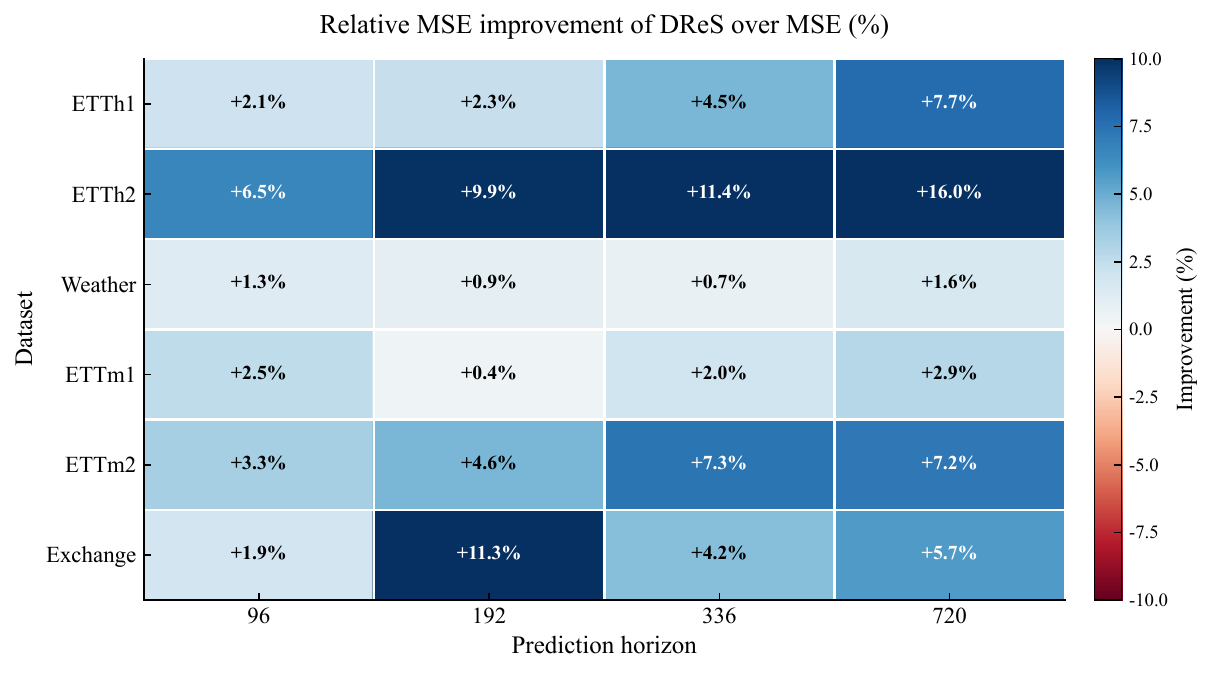}
    \caption{Relative MSE improvement of DReS over standard MSE training. Each cell averages the percentage MSE change over all backbones with both results available for the corresponding dataset--horizon pair. Blue positive values indicate lower error with DReS, while red negative values indicate degradation; large gains include long-horizon ETTh2 and ETTm2.}
    \label{fig:e2_heatmap}
\end{figure}

\paragraph{Generalization across backbones.}
DReS improves MSE on all 5 backbones (iTransformer, PatchTST, DLinear, FreTS, TimesNet) on the majority of comparable configurations, achieving 24/24 on both iTransformer and FreTS---the latter confirming that DReS provides complementary supervision even for a frequency-domain forecasting backbone. Figure~\ref{fig:e2_heatmap} summarizes the relative MSE improvement across datasets and horizons.

\subsection{Comparison with Other Loss Functions}
We compare DReS with DBLoss and PSLoss, a patch-statistics loss, under the same protocol (Table~\ref{tab:loss_comp_itrans}). DReS attains the lowest MSE and MAE on all ETTh1 horizons, and it achieves the best ETTh2 MSE on all horizons with MAE best or second-best. On ETTm2, DReS is best in MSE at horizons $96/192/720$, while DBLoss has a slight edge at $336$ and on several MAE cells. Overall, DReS remains competitive with existing structure-aware losses and wins most clearly on ETTh1/ETTh2.

\begin{table}[!b]
\centering
\caption{Same-protocol comparison of loss functions on iTransformer. We report test MSE and MAE over 4 prediction horizons, with Avg denoting their mean. Within each dataset--horizon--metric cell, the best result is in \textbf{bold} and the second-best is \underline{underlined}; the Ours column denotes DReS.}
\label{tab:loss_comp_itrans}
\scriptsize
\setlength{\tabcolsep}{1.15pt}
\renewcommand{\arraystretch}{0.82}
\begin{tabular}{cc|cc|cc|cc|cc}
\toprule
\multirow{2}{*}{Dataset} & \multirow{2}{*}{Horizon}
& \multicolumn{2}{c|}{MSE loss}
& \multicolumn{2}{c|}{DBLoss}
& \multicolumn{2}{c|}{PSLoss}
& \multicolumn{2}{c}{\textcolor{oursrule}{Ours}} \\
\cmidrule(lr){3-4}\cmidrule(lr){5-6}\cmidrule(lr){7-8}\cmidrule(lr){9-10}
& & MSE & MAE & MSE & MAE & MSE & MAE & MSE & MAE \\
\midrule
\multirow{5}{*}{\rotatebox{90}{ETTh1}}
& 96  & 0.386 & 0.405 & \snd{0.385} & \snd{0.403} & 0.398 & 0.409 & \best{0.380} & \best{0.399} \\
& 192 & 0.441 & 0.436 & \snd{0.437} & \snd{0.432} & 0.445 & 0.435 & \best{0.430} & \best{0.425} \\
& 336 & 0.487 & 0.458 & \snd{0.478} & \snd{0.452} & 0.487 & 0.459 & \best{0.471} & \best{0.445} \\
& 720 & \snd{0.503} & 0.491 & 0.508 & \snd{0.478} & 0.507 & 0.488 & \best{0.476} & \best{0.472} \\
& Avg & 0.454 & 0.448 & \snd{0.452} & \snd{0.441} & 0.459 & 0.448 & \best{0.439} & \best{0.435} \\
\midrule
\multirow{5}{*}{\rotatebox{90}{ETTh2}}
& 96  & \snd{0.297} & 0.349 & 0.310 & \snd{0.346} & 0.298 & \snd{0.346} & \best{0.296} & \best{0.341} \\
& 192 & 0.380 & 0.400 & \snd{0.373} & \snd{0.389} & 0.383 & 0.399 & \best{0.364} & \best{0.386} \\
& 336 & 0.428 & 0.432 & \snd{0.424} & \snd{0.426} & 0.452 & 0.442 & \best{0.404} & \best{0.419} \\
& 720 & 0.427 & 0.445 & \snd{0.420} & \best{0.436} & 0.426 & 0.443 & \best{0.416} & \snd{0.437} \\
& Avg & 0.383 & 0.407 & \snd{0.382} & \snd{0.399} & 0.390 & 0.408 & \best{0.370} & \best{0.396} \\
\midrule
\multirow{5}{*}{\rotatebox{90}{ETTm2}}
& 96  & 0.180 & 0.264 & \snd{0.175} & \best{0.252} & 0.184 & 0.261 & \best{0.174} & \best{0.252} \\
& 192 & 0.250 & 0.309 & \snd{0.243} & \best{0.297} & 0.253 & 0.308 & \best{0.242} & \snd{0.298} \\
& 336 & 0.311 & 0.348 & \best{0.303} & \best{0.336} & 0.316 & 0.348 & \snd{0.304} & \snd{0.338} \\
& 720 & 0.412 & 0.407 & \snd{0.406} & \snd{0.398} & 0.419 & 0.405 & \best{0.400} & \best{0.394} \\
& Avg & 0.288 & 0.332 & \snd{0.282} & \best{0.321} & 0.293 & 0.331 & \best{0.280} & \best{0.321} \\
\bottomrule
\end{tabular}
\end{table}

\subsection{Mechanism Evidence}\label{subsec:mech}
Beyond aggregate forecasting accuracy, DReS improves the targeted low-energy behavior. Additional analyses in the appendix show that low-energy spectral error is reduced on all five FreTS analysis settings ($-4.0\%$ to $-86.2\%$), while Table~\ref{tab:param_grad_redistribution_backbones} shows that the residual-component parameter-gradient share increases across Transformer, MLP/frequency, and linear backbones. Thus, the gain is consistent with the intended gradient-redistribution effect rather than only an aggregate-error reduction.

\begin{table}[!b]
\centering
\caption{Parameter-level residual-component gradient redistribution at the 720-step horizon. MSE and DReS report residual-component parameter-gradient share (\%), and Gain is the difference in percentage points.}
\label{tab:param_grad_redistribution_backbones}
\small
\setlength{\tabcolsep}{5pt}
\renewcommand{\arraystretch}{1.08}
\begin{tabular}{llccc}
\toprule
Model & Dataset & MSE & DReS & Gain \\
\midrule
\multirow{3}{*}{iTransformer}
& ETTh2   & 40.38 & 44.25 & +3.87 \\
& ETTm1   & 15.07 & 27.33 & +12.26 \\
& Weather & 32.86 & 43.54 & +10.68 \\
\midrule
\multirow{3}{*}{FreTS}
& ETTh2   & 18.08 & 30.73 & +12.65 \\
& ETTm1   & 25.03 & 39.20 & +14.17 \\
& Weather & 18.74 & 28.31 & +9.57 \\
\midrule
\multirow{3}{*}{DLinear}
& ETTh2   & 25.40 & 34.59 & +9.19 \\
& ETTm1   & 33.41 & 46.49 & +13.08 \\
& Weather & 21.71 & 32.38 & +10.67 \\
\bottomrule
\end{tabular}
\end{table}
\subsection{Ablation and Sensitivity Analysis}
\label{sec:ablation_sensitivity}

We ablate four design choices: the partition strategy, dual-component supervision, the dominant-frequency count $k$, and DC retention.

\subsubsection{Effect of the Frequency-Partition Strategy}
\label{sec:ablation_strategy}

The partition controls which frequencies receive dominant-component or residual-component supervision, but it does not discard information (Proposition~\ref{prop:completeness}). It is also not a low-pass filter: only \mbox{fixed-low} uses the lowest band, whereas \mbox{target}, \mbox{pred}, and \mbox{mixed} select dominant frequencies by magnitude.

With $\alpha=0$ and $\beta=1$ to remove the global spectral term, the three magnitude-based strategies perform similarly (Table~\ref{tab:e3_strategy_multi}). The target-guided mask gives the best average MSE of $0.374$, while fixed-band and random masks are less stable.

\begin{table}[tbp]
\centering
\caption{Dominant-frequency partition strategies on ETTh2 with iTransformer. We report test MSE for 4 horizons and their average under $\alpha=0$, $\beta=1$, and $k=5$. The \mbox{target}, \mbox{pred}, and \mbox{mixed} strategies select dominant frequencies by spectral magnitude: \mbox{target} uses the ground-truth future sequence, \mbox{pred} uses the model prediction, and \mbox{mixed} combines both spectral sources; \mbox{Left}, \mbox{Right}, and \mbox{random} use non-adaptive selections from the low-frequency side, high-frequency side, and random indices, respectively. The best result is in \textbf{bold} and the second-best is \underline{underlined}.}
\label{tab:e3_strategy_multi}
\small
\setlength{\tabcolsep}{4.2pt}
\renewcommand{\arraystretch}{1.08}
\begin{tabular}{llccccc}
\toprule
Type & Strategy & 96 & 192 & 336 & 720 & Avg \\
\midrule
\multirow{3}{*}{\textbf{Adaptive}}
& target      & \snd{0.295} & \best{0.369} & \best{0.410} & \best{0.422} & \best{0.374} \\
& pred        & \best{0.293} & \snd{0.370} & \snd{0.416} & 0.434 & \snd{0.378} \\
& mixed       & \snd{0.295} & \snd{0.370} & 0.438 & 0.427 & 0.382 \\
\midrule
\multirow{3}{*}{\textbf{Fixed}}
& Left        & 0.296 & \snd{0.370} & 0.444 & \snd{0.423} & 0.383 \\
& Right       & 0.301 & 0.379 & 0.419 & 0.439 & 0.385 \\
& random      & 0.298 & 0.375 & \snd{0.416} & 0.434 & 0.381 \\
\bottomrule
\end{tabular}
\end{table}

\subsubsection{Necessity of Dual-Component Supervision}
\label{sec:ablation_dual}

Table~\ref{tab:e4_e9_combined}(A) compares baseline, Dominant-only, Residual-only, and Dominant+Residual supervision on ETTh2 at horizon $720$. Dominant+Residual is best on both backbones: DLinear MSE drops from $0.803$ to $0.540$ ($-32.8\%$), and iTransformer from $0.427$ to $0.416$ ($-2.6\%$). The single-component variants show that the dominant and residual components are complementary: one preserves global structure, while the other captures local variation.

\begin{table}[tbp]
\centering
\caption{Ablations for the two DReS component choices. Panel (A) compares Dominant-only, Residual-only, and Dominant+Residual supervision on ETTh2 at horizon 720; Panel (B) tests whether retaining the DC (zero-frequency average-level) component helps on ETTh1. The best result is in \textbf{bold}, and the shaded Dominant+Residual column denotes the full DReS design.}
\label{tab:e4_e9_combined}
\small
\setlength{\tabcolsep}{1.7pt}
\renewcommand{\arraystretch}{1.08}
\begin{tabular}{llcccc}
\toprule
\multicolumn{6}{l}{\textbf{(A) Dual-component contribution} --- ETTh2, horizon 720} \\
\midrule
Back. & Metric & Baseline & Dominant & Residual & \textcolor{oursrule}{\textbf{\begin{tabular}{@{}c@{}}Dominant+\\Residual\end{tabular}}} \\
\midrule
\multirow{2}{*}{DLinear}
& MSE & 0.803 & \snd{0.604} & 2.116 & \cellcolor{oursbg}\best{0.540} \\
& MAE & 0.659 & \snd{0.550} & 1.101 & \cellcolor{oursbg}\best{0.519} \\
\addlinespace[1.5pt]
\multirow{2}{*}{iTrans.}
& MSE & 0.427 & 0.501 & \snd{0.431} & \cellcolor{oursbg}\best{0.416} \\
& MAE & 0.445 & 0.479 & 0.454 & \cellcolor{oursbg}\best{0.437} \\
\midrule
\multicolumn{6}{l}{\textbf{(B) DC retention} --- ETTh1} \\
\midrule
Horiz. & Retain DC & MSE & MAE & $R^2$ & MAPE \\
\midrule
\multirow{2}{*}{96}
& No  & \best{0.3815} & 0.3915 & 0.6558 & 9.3560 \\
& Yes & \best{0.3815} & \best{0.3911} & 0.6558 & \best{9.3264} \\
\addlinespace[1.5pt]
\multirow{2}{*}{720}
& No  & 0.4965 & 0.4975 & 0.5450 & \best{8.5706} \\
& Yes & \best{0.4863} & \best{0.4878} & \best{0.5543} & 8.6632 \\
\bottomrule
\end{tabular}
\end{table}

\subsubsection{Coverage and Loss Weights}
\label{sec:ablation_coverage}

\begin{figure}[tbp]
    \centering
    \includegraphics[width=0.82\columnwidth]{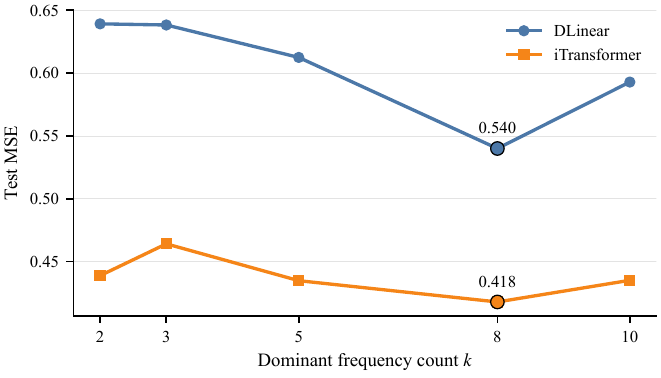}
    \caption{Dominant-structure coverage sensitivity on ETTh2 at horizon 720. The curves plot test error as the number of dominant frequencies $k$ changes. Both backbones remain stable near $k\in\{5,8\}$, while too small or too large a $k$ causes the error to rebound; the default $k=8$ lies inside this stable range.}
    \label{fig:e6_topk_sensitivity}
\end{figure}

\paragraph{Coverage ($k$).}
We sweep $k\in\{2,3,5,8,10\}$ while keeping other settings fixed (Figure~\ref{fig:e6_topk_sensitivity}). Both backbones are stable near $k\in\{5,8\}$ and reach their lowest MSE at $k=8$ on ETTh2 horizon 720; performance rebounds when $k$ is too large. Table~\ref{tab:e4_e9_combined}(B) further supports retaining the DC (zero-frequency average-level) component under our preprocessing convention.


\paragraph{Loss weights.}
Additional sweeps are reported in the appendix. Replacing dominant-component $L_1$ with MSE is worse in all 6 ETTh2 settings, $\alpha$ has only about $0.10\%$ effect on MSE, and removing residual supervision increases MSE by about $4.5\%$.

\section{Conclusion}
To address the frequency‑insensitivity of point‑wise losses, we propose DReS that balances dominant and residual spectral supervision for time-series forecasting. It builds a top-$k$ dominant-frequency mask from the target spectrum and applies the same mask to both the prediction and the target, yielding a lossless decomposition into dominant and residual components. It uses $L_1$ loss on the dominant component to limit excessive gradient growth and MSE on the residual component to give larger residual errors stronger updates, together with a lightweight spectral-consistency term. Across 120 settings covering 5 backbones, 6 datasets, and 4 prediction horizons, DReS reduces MSE in 103 settings and MAE in 109, with average relative reductions of $4.94\%$ and $4.48\%$, respectively, demonstrating it is model‑agnostic. Further analyses show lower residual spectral error and a larger residual share of the parameter gradient, supporting the intended rebalancing effect. These results show that rebalancing supervision across spectral components is an effective way to improve forecasting accuracy.


\appendix
\section{Additional Theoretical Details}
\label{app:theory_details}

\paragraph{Detailed proof of lossless splitting.}
The lossless identity in Proposition~1 of the main paper holds at the function level: although $\mathrm{rFFT}$ maps a real length-$L$ signal to the non-negative half-spectrum, $\mathrm{irFFT}\circ\mathrm{rFFT}$ is the identity map on $\mathbb{R}^{L}$. With complementary masks,
\begin{align*}
P_{\mathrm{dom}}(\mathbf{z})&+P_{\mathrm{res}}(\mathbf{z})\\
&=\mathrm{irFFT}\bigl(
(\mathbf{M}_{\mathrm{dom}}+\mathbf{M}_{\mathrm{res}})
\odot\mathrm{rFFT}(\mathbf{z})\bigr)\\
&=\mathbf{z}.
\end{align*}
Idempotence follows from $\mathbf{M}_{s}^{2}=\mathbf{M}_{s}$. For self-adjointness, the half-spectrum mask lifts to a conjugate-symmetric full-spectrum mask $\tilde{\mathbf{M}}_{s}\in\{0,1\}^{L}$. With the unitary full DFT matrix $\mathbf{U}$,
\[
P_{s}=\mathbf{U}^{\mathrm{H}}\operatorname{diag}(\tilde{\mathbf{M}}_{s})\mathbf{U}.
\]
Because the lifted mask is real and conjugate-symmetric, $P_s$ maps real signals to real signals; since the diagonal mask is Hermitian, $P_s$ is self-adjoint on $\mathbb{R}^{L}$. Thus each component is an orthogonal projection, and the two projected ranges are complementary.

\paragraph{Detailed proof of dominant-component gradient clamping.}
Let $\mathbf{r}=\hat{\mathbf{y}}-\mathbf{y}$. For the dominant component,
\[
\nabla_{\hat{\mathbf{y}}}\|P_{\mathrm{dom}}\mathbf{r}\|_{1}
=P_{\mathrm{dom}}\operatorname{sign}(P_{\mathrm{dom}}\mathbf{r}),
\]
using the convention $\operatorname{sign}(0)=0$. Since $P_{\mathrm{dom}}$ is an orthogonal projection, its operator norm is one, and
\[
\bigl\|P_{\mathrm{dom}}\operatorname{sign}(P_{\mathrm{dom}}\mathbf{r})\bigr\|_{2}
\le \|\operatorname{sign}(P_{\mathrm{dom}}\mathbf{r})\|_{2}
\le \sqrt{L}.
\]
This bound is independent of $\|P_{\mathrm{dom}}\mathbf{r}\|$. By contrast, replacing dominant-component $L_1$ with dominant-component MSE gives a gradient proportional to $P_{\mathrm{dom}}\mathbf{r}$, whose norm grows with the dominant-component error magnitude. This is the mechanism by which dominant-component $L_1$ limits dominant-component gradient growth while residual-component MSE preserves sensitivity to residual-component errors.

\paragraph{General gradient-redistribution view.}
The same idea applies to any complementary projections $P_1+P_2=\text{identity map}$ with component losses $\|P_i\mathbf{r}\|_{p_i}^{p_i}$. The component-$i$ gradient scales as $\|P_i\mathbf{r}\|^{p_i-1}$ up to constants independent of the residual magnitude. Choosing $p_1<p_2$ therefore reduces the growth rate of component 1 relative to component 2. DReS instantiates this principle with $p_1=1$ for the dominant component and $p_2=2$ for the residual component.

\section{Mechanism Analysis}
\label{app:mechanism}

\paragraph{Low-energy spectral error.}
Let $\hat{\mathbf{X}}=\mathrm{rFFT}(\hat{\mathbf{y}})$ and $\mathbf{X}=\mathrm{rFFT}(\mathbf{y})$. We partition non-\textbf{DC} (\textbf{direct-current}, zero-frequency average-level) frequencies into energy bins according to $|\mathbf{X}|^{2}$ and compute
\begin{equation}
\mathrm{Err}_{\mathrm{rel}}(\mathcal{B})=\frac{1}{|\mathcal{B}|}\sum_{j\in\mathcal{B}}\frac{|\hat{X}_{j}-X_{j}|}{|X_{j}|+\varepsilon},
\end{equation}
where $\mathcal{B}\in\{\mathrm{Low},\mathrm{High}\}$ and $\varepsilon{=}10^{-8}$. Table~\ref{tab:mech} reports the relative reduction $\Delta\%$ of DReS over the baseline.

\begin{table}[ht!]
\centering
\caption{Local paired mechanism analysis on FreTS. Low/High report $\Delta\%=(\mathrm{DReS}-\mathrm{Base})/\mathrm{Base}\times100$; negative blue values indicate lower spectral error under DReS.}
\label{tab:mech}
\small
\setlength{\tabcolsep}{4.5pt}
\renewcommand{\arraystretch}{1.05}
\begin{tabular}{llcc >{\columncolor{oursbg}}c >{\columncolor{oursbg}}c}
\toprule
& & MSE & MAE & Low & High \\
Dataset & Model & \textcolor{oursrule}{DReS} & \textcolor{oursrule}{DReS} & \textcolor{oursrule}{$\Delta$\%} & \textcolor{oursrule}{$\Delta$\%} \\
\midrule
ETTh1   & FreTS & \best{0.454} & \best{0.446} & \textcolor{oursrule}{$-4.0$}  & \textcolor{oursrule}{$-1.0$}  \\
ETTh2   & FreTS & \best{0.420} & \best{0.432} & \textcolor{oursrule}{$-9.6$}  & \textcolor{oursrule}{$-50.3$} \\
ETTm1   & FreTS & \best{0.395} & \best{0.400} & \textcolor{oursrule}{$-31.1$} & \textcolor{oursrule}{$-3.3$}  \\
ETTm2   & FreTS & \best{0.295} & \best{0.338} & \textcolor{oursrule}{$-21.7$} & \textcolor{oursrule}{$+0.3$}  \\
Weather & FreTS & \best{0.243} & \best{0.277} & \textcolor{oursrule}{$-86.2$} & \textcolor{oursrule}{$-7.0$}  \\
\bottomrule
\end{tabular}
\end{table}

\section{Additional Ablations}
\label{app:sensitivity}

\begin{figure}[ht!]
    \centering
    \includegraphics[width=0.74\columnwidth]{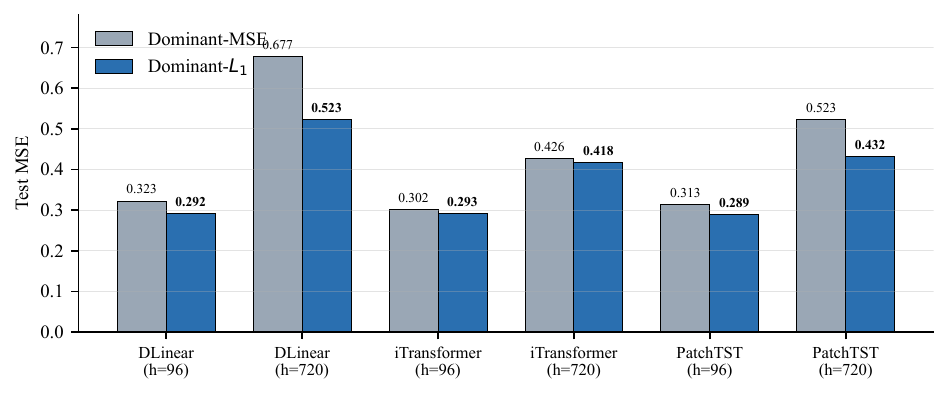}
    \caption{Dominant-component norm ablation on ETTh2. Only the dominant-component norm changes; dominant-component $L_1$ yields lower error than dominant-component MSE in all six settings.}
    \label{fig:top_norm_ablation}
\end{figure}

\paragraph{Dominant-component norm.}
We keep the partition, residual-component MSE, global spectral term, $k=8$, DC retention, and all training hyperparameters fixed, and only replace the dominant-component $L_1$ loss with MSE. Figure~\ref{fig:top_norm_ablation} shows that dominant-component $L_1$ yields lower error than dominant-component MSE in all six settings.

\begin{figure}[ht!]
    \centering
    \includegraphics[width=0.76\columnwidth]{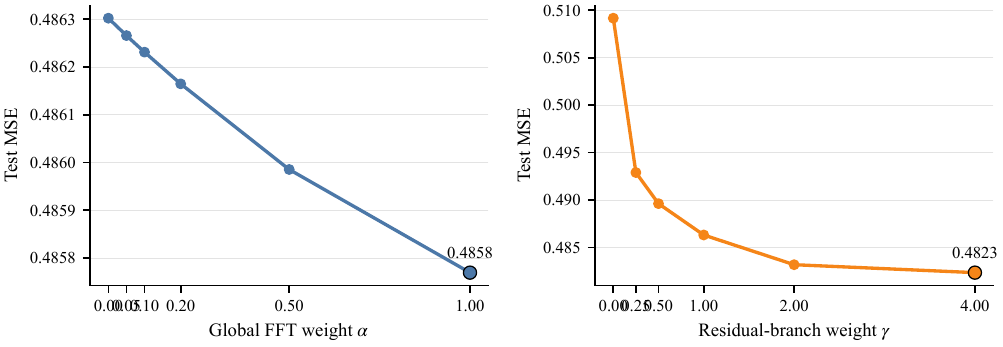}
    \caption{Loss-weight sensitivity on ETTh1 at horizon 720 with DLinear. Panel (a) varies $\alpha$, and panel (b) varies $\gamma$.}
    \label{fig:e7_e8_weight_sensitivity}
\end{figure}

\paragraph{Loss-weight sensitivity.}
Tables~\ref{tab:e7_alpha_sensitivity} and~\ref{tab:e8_gamma_sensitivity} report the $\alpha$ and $\gamma$ sweeps, while Figure~\ref{fig:e7_e8_weight_sensitivity} visualizes the corresponding MSE curves.

\begin{table}[ht!]
\centering
\caption{Sensitivity of the global frequency-domain weight $\alpha$ on ETTh1 at horizon 720 with DLinear.}
\label{tab:e7_alpha_sensitivity}
\footnotesize
\setlength{\tabcolsep}{2.0pt}
\renewcommand{\arraystretch}{1.0}
\begin{tabular}{lcccccc}
\toprule
Metric & $\alpha=0$ & $\alpha=0.05$ & $\alpha=0.1$ & $\alpha=0.2$ & $\alpha=0.5$ & $\alpha=1$ \\
\midrule
MSE & 0.4863 & 0.4863 & 0.4862 & 0.4862 & \snd{0.4860} & \best{0.4858} \\
MAE & 0.4878 & 0.4877 & 0.4877 & 0.4877 & \snd{0.4875} & \best{0.4874} \\
\bottomrule
\end{tabular}
\end{table}

\noindent\textbf{Residual weight ($\gamma$) sweep.}
We next vary the residual-component weight $\gamma$ while keeping all other settings fixed. As shown in Table~\ref{tab:e8_gamma_sensitivity}, increasing $\gamma$ from $0$ (no residual supervision) to $1$ reduces MSE from $0.5092$ to $0.4863$, and further gains are observed up to $\gamma=4$, confirming that the residual component contributes meaningful predictive signal.

\begin{table}[ht!]
\centering
\caption{Sensitivity of the residual-component weight $\gamma$ on ETTh1 at horizon 720 with DLinear.}
\label{tab:e8_gamma_sensitivity}
\footnotesize
\setlength{\tabcolsep}{2.8pt}
\renewcommand{\arraystretch}{0.98}
\begin{tabular}{lcccccc}
\toprule
Metric & $\gamma=0$ & $\gamma=0.25$ & $\gamma=0.5$ & $\gamma=1$ & $\gamma=2$ & $\gamma=4$ \\
\midrule
MSE & 0.5092 & 0.4929 & 0.4896 & 0.4863 & \snd{0.4832} & \best{0.4823} \\
MAE & 0.5020 & 0.4909 & 0.4892 & \snd{0.4878} & \best{0.4869} & 0.4881 \\
\bottomrule
\end{tabular}
\end{table}

Figure~\ref{fig:e7_e8_weight_sensitivity} visualizes the MSE curves for both the $\alpha$ and $\gamma$ sweeps, corroborating the tabular results above.

\newpage
\section{Component-Level Analysis}
\label{app:component_diag}
\paragraph{Error-component analysis.}
The component-error structure differs markedly across datasets: ETTh1/ETTh2 have high normalized residual-to-dominant ratios (Ratio$_{\mathrm{MSE}}\approx3.5$), whereas Weather is lower ($0.84$). Combined with the dual-component ablation showing that Residual-only supervision raises MSE, the residual component carries effective predictive information; the gain of DReS does not come solely from dominant-component improvement.

\begin{table}[htbp]
\centering
\caption{Component-level analysis of DLinear+DReS. We report final forecasting MSE/MAE and component-level metrics. Ratio$_{\mathrm{MSE}}$ and Ratio$_{L1}$ are scale-normalized residual-to-dominant ratios under MSE and L1, respectively; Dominant and Residual report raw component errors on their native scales rather than the numerator and denominator of the ratio columns. Larger normalized residual ratios on ETTh1/ETTh2 indicate that the residual component carries nontrivial predictive structure.}
\label{tab:component_diag}
\small
\setlength{\tabcolsep}{2.6pt}
\begin{tabular}{lcccccc}
\toprule
Dataset & MSE & MAE & Ratio$_{\mathrm{MSE}}$ & Ratio$_{L1}$ & Dominant & Residual \\
\midrule
Weather & 0.262 & 0.295 & 0.843 & 0.612 & 3.219 & 0.080 \\
ETTh1 & 0.446 & 0.441 & 3.515 & 1.540 & 1.590 & 0.251 \\
ETTh2 & 0.416 & 0.430 & 3.456 & 1.830 & 1.997 & 0.062 \\
ETTm1 & 0.398 & 0.397 & 1.215 & 0.934 & 2.540 & 0.157 \\
ETTm2 & 0.287 & 0.335 & 1.360 & 1.097 & 1.641 & 0.046 \\
\bottomrule
\end{tabular}
\end{table}

\noindent These component-level analyses confirm that the residual component carries structured predictive information across datasets, and that DReS effectively balances supervision between dominant and residual components.

\bibliography{references}

@article{zhou2021informer,
  title={Informer: Beyond Efficient Transformer for Long Sequence Time-Series Forecasting},
  volume={35},
  ISSN={2159-5399},
  url={http://dx.doi.org/10.1609/aaai.v35i12.17325},
  DOI={10.1609/aaai.v35i12.17325},
  number={12},
  journal={Proceedings of the AAAI Conference on Artificial Intelligence},
  publisher={Association for the Advancement of Artificial Intelligence (AAAI)},
  author={Zhou, Haoyi and Zhang, Shanghang and Peng, Jieqi and Zhang, Shuai and Li, Jianxin and Xiong, Hui and Zhang, Wancai},
  year={2021},
  month={May},
  pages={11106--11115}
}

@inproceedings{wu2023timesnet,
  author       = {Haixu Wu and
                  Tengge Hu and
                  Yong Liu and
                  Hang Zhou and
                  Jianmin Wang and
                  Mingsheng Long},
  title        = {TimesNet: Temporal 2D-Variation Modeling for General Time Series Analysis},
  booktitle    = {The Eleventh International Conference on Learning Representations,
                  {ICLR} 2023, Kigali, Rwanda, May 1-5, 2023},
  publisher    = {OpenReview.net},
  year         = {2023},
  url          = {https://openreview.net/forum?id=ju\_Uqw384Oq},
  bibsource    = {dblp computer science bibliography, https://dblp.org}
}

@article{zeng2023dlinear,
  title={Are Transformers Effective for Time Series Forecasting?},
  volume={37},
  ISSN={2159-5399},
  url={http://dx.doi.org/10.1609/aaai.v37i9.26317},
  DOI={10.1609/aaai.v37i9.26317},
  number={9},
  journal={Proceedings of the AAAI Conference on Artificial Intelligence},
  publisher={Association for the Advancement of Artificial Intelligence (AAAI)},
  author={Zeng, Ailing and Chen, Muxi and Zhang, Lei and Xu, Qiang},
  year={2023},
  month={June},
  pages={11121--11128}
}

@inproceedings{nie2023patchtst,
  author       = {Yuqi Nie and
                  Nam H. Nguyen and
                  Phanwadee Sinthong and
                  Jayant Kalagnanam},
  title        = {A Time Series is Worth 64 Words: Long-term Forecasting with Transformers},
  booktitle    = {The Eleventh International Conference on Learning Representations,
                  {ICLR} 2023, Kigali, Rwanda, May 1-5, 2023},
  publisher    = {OpenReview.net},
  year         = {2023},
  url          = {https://openreview.net/forum?id=Jbdc0vTOcol},
  bibsource    = {dblp computer science bibliography, https://dblp.org}
}

@inproceedings{liu2024itransformer,
  author       = {Yong Liu and
                  Tengge Hu and
                  Haoran Zhang and
                  Haixu Wu and
                  Shiyu Wang and
                  Lintao Ma and
                  Mingsheng Long},
  title        = {iTransformer: Inverted Transformers Are Effective for Time Series
                  Forecasting},
  booktitle    = {The Twelfth International Conference on Learning Representations,
                  {ICLR} 2024, Vienna, Austria, May 7-11, 2024},
  publisher    = {OpenReview.net},
  year         = {2024},
  url          = {https://openreview.net/forum?id=JePfAI8fah},
  bibsource    = {dblp computer science bibliography, https://dblp.org}
}

@inproceedings{zhou2022fedformer,
  author       = {Tian Zhou and
                  Ziqing Ma and
                  Qingsong Wen and
                  Xue Wang and
                  Liang Sun and
                  Rong Jin},
  title        = {FEDformer: Frequency Enhanced Decomposed Transformer for Long-term
                  Series Forecasting},
  booktitle    = {Proceedings of the 39th International Conference on Machine
                  Learning},
  series       = {Proceedings of Machine Learning Research},
  volume       = {162},
  pages        = {27268--27286},
  year         = {2022},
  publisher    = {{PMLR}},
  url          = {https://proceedings.mlr.press/v162/zhou22g.html},
  bibsource    = {dblp computer science bibliography, https://dblp.org}
}

@inproceedings{lin2024sparsetsf,
  author       = {Shengsheng Lin and
                  Weiwei Lin and
                  Wentai Wu and
                  Haojun Chen and
                  Junjie Yang},
  editor       = {Ruslan Salakhutdinov and
                  Zico Kolter and
                  Katherine A. Heller and
                  Adrian Weller and
                  Nuria Oliver and
                  Jonathan Scarlett and
                  Felix Berkenkamp},
  title        = {SparseTSF: Modeling Long-term Time Series Forecasting with *1k* Parameters},
  booktitle    = {Forty-first International Conference on Machine Learning, {ICML} 2024,
                  Vienna, Austria, July 21-27, 2024},
  series       = {Proceedings of Machine Learning Research},
  volume       = {235},
  pages        = {30211--30226},
  publisher    = {{PMLR} / OpenReview.net},
  year         = {2024},
  url          = {https://proceedings.mlr.press/v235/lin24n.html},
  bibsource    = {dblp computer science bibliography, https://dblp.org}
}

@article{lin2026segrnn,
  title={SegRNN: Segment Recurrent Neural Network for Long-Term Time-Series Forecasting},
  volume={13},
  ISSN={2372-2541},
  url={http://dx.doi.org/10.1109/jiot.2025.3647705},
  DOI={10.1109/jiot.2025.3647705},
  number={5},
  journal={IEEE Internet of Things Journal},
  publisher={Institute of Electrical and Electronics Engineers (IEEE)},
  author={Lin, Shengsheng and Lin, Weiwei and Wu, Wentai and Zhao, Feiyu and Mo, Ruichao and Zhang, Haotong},
  year={2026},
  month={Mar},
  pages={9861--9871}
}

@inproceedings{chen2016xgboost,
  series={KDD '16},
  title={XGBoost: A Scalable Tree Boosting System},
  url={http://dx.doi.org/10.1145/2939672.2939785},
  DOI={10.1145/2939672.2939785},
  booktitle={Proceedings of the 22nd ACM SIGKDD International Conference on Knowledge Discovery and Data Mining},
  publisher={ACM},
  author={Chen, Tianqi and Guestrin, Carlos},
  year={2016},
  month={Aug},
  pages={785--794},
  collection={KDD '16}
}

@inproceedings{ke2017lightgbm,
  author       = {Guolin Ke and
                  Qi Meng and
                  Thomas Finley and
                  Taifeng Wang and
                  Wei Chen and
                  Weidong Ma and
                  Qiwei Ye and
                  Tie{-}Yan Liu},
  editor       = {Isabelle Guyon and
                  Ulrike von Luxburg and
                  Samy Bengio and
                  Hanna M. Wallach and
                  Rob Fergus and
                  S. V. N. Vishwanathan and
                  Roman Garnett},
  title        = {LightGBM: {A} Highly Efficient Gradient Boosting Decision Tree},
  booktitle    = {Advances in Neural Information Processing Systems 30: Annual Conference
                  on Neural Information Processing Systems 2017, December 4-9, 2017,
                  Long Beach, CA, {USA}},
  pages        = {3146--3154},
  year         = {2017},
  url          = {https://proceedings.neurips.cc/paper/2017/hash/6449f44a102fde848669bdd9eb6b76fa-Abstract.html},
  bibsource    = {dblp computer science bibliography, https://dblp.org}
}

@inproceedings{cuturi2017softdtw,
  author       = {Marco Cuturi and
                  Mathieu Blondel},
  editor       = {Doina Precup and
                  Yee Whye Teh},
  title        = {Soft-DTW: a Differentiable Loss Function for Time-Series},
  booktitle    = {Proceedings of the 34th International Conference on Machine Learning,
                  {ICML} 2017, Sydney, NSW, Australia, 6-11 August 2017},
  series       = {Proceedings of Machine Learning Research},
  volume       = {70},
  pages        = {894--903},
  publisher    = {{PMLR}},
  year         = {2017},
  url          = {http://proceedings.mlr.press/v70/cuturi17a.html},
  bibsource    = {dblp computer science bibliography, https://dblp.org}
}

@inproceedings{leguen2019dilate,
  author       = {Vincent Le Guen and
                  Nicolas Thome},
  editor       = {Hanna M. Wallach and
                  Hugo Larochelle and
                  Alina Beygelzimer and
                  Florence d'Alch{\'{e}}{-}Buc and
                  Emily B. Fox and
                  Roman Garnett},
  title        = {Shape and Time Distortion Loss for Training Deep Time Series Forecasting
                  Models},
  booktitle    = {Advances in Neural Information Processing Systems 32: Annual Conference
                  on Neural Information Processing Systems 2019, NeurIPS 2019, December
                  8-14, 2019, Vancouver, BC, Canada},
  pages        = {4191--4203},
  year         = {2019},
  url          = {https://proceedings.neurips.cc/paper/2019/hash/466accbac9a66b805ba50e42ad715740-Abstract.html},
  bibsource    = {dblp computer science bibliography, https://dblp.org}
}

@article{lee2022tildeq,
  author       = {Hyunwook Lee and
                  Chunggi Lee and
                  Hongkyu Lim and
                  Sungahn Ko},
  title        = {{TILDE-Q:} {A} Transformation Invariant Loss Function for Time-Series
                  Forecasting},
  journal      = {CoRR},
  volume       = {abs/2210.15050},
  year         = {2022},
  url          = {https://doi.org/10.48550/arXiv.2210.15050},
  doi          = {10.48550/ARXIV.2210.15050},
  eprinttype   = {arXiv},
  eprint       = {2210.15050},
  bibsource    = {dblp computer science bibliography, https://dblp.org}
}

@inproceedings{wang2025fredf,
  author       = {Hao Wang and
                  Lichen Pan and
                  Yuan Shen and
                  Zhichao Chen and
                  Degui Yang and
                  Yifei Yang and
                  Sen Zhang and
                  Xinggao Liu and
                  Haoxuan Li and
                  Dacheng Tao},
  title        = {FreDF: Learning to Forecast in the Frequency Domain},
  booktitle    = {The Thirteenth International Conference on Learning Representations,
                  {ICLR} 2025, Singapore, April 24-28, 2025},
  publisher    = {OpenReview.net},
  year         = {2025},
  url          = {https://openreview.net/forum?id=4A9IdSa1ul},
  bibsource    = {dblp computer science bibliography, https://dblp.org}
}

@inproceedings{kudrat2025psloss,
  author       = {Dilfira Kudrat and
                  Zongxia Xie and
                  Yanru Sun and
                  Tianyu Jia and
                  Qinghua Hu},
  editor       = {Aarti Singh and
                  Maryam Fazel and
                  Daniel Hsu and
                  Simon Lacoste{-}Julien and
                  Felix Berkenkamp and
                  Tegan Maharaj and
                  Kiri Wagstaff and
                  Jerry Zhu},
  title        = {Patch-wise Structural Loss for Time Series Forecasting},
  booktitle    = {Forty-second International Conference on Machine Learning, {ICML}
                  2025, Vancouver, BC, Canada, July 13-19, 2025},
  series       = {Proceedings of Machine Learning Research},
  volume       = {267},
  pages        = {31841--31859},
  publisher    = {{PMLR} / OpenReview.net},
  year         = {2025},
  url          = {https://proceedings.mlr.press/v267/kudrat25a.html},
  bibsource    = {dblp computer science bibliography, https://dblp.org}
}

@article{qiu2025dbloss,
  author       = {Xiangfei Qiu and
                  Xingjian Wu and
                  Hanyin Cheng and
                  Xvyuan Liu and
                  Chenjuan Guo and
                  Jilin Hu and
                  Bin Yang},
  title        = {DBLoss: Decomposition-based Loss Function for Time Series Forecasting},
  journal      = {CoRR},
  volume       = {abs/2510.23672},
  year         = {2025},
  url          = {https://doi.org/10.48550/arXiv.2510.23672},
  doi          = {10.48550/ARXIV.2510.23672},
  eprinttype   = {arXiv},
  eprint       = {2510.23672},
  bibsource    = {dblp computer science bibliography, https://dblp.org}
}

@inproceedings{xu2024fits,
  author       = {Zhijian Xu and
                  Ailing Zeng and
                  Qiang Xu},
  title        = {{FITS:} Modeling Time Series with 10k Parameters},
  booktitle    = {The Twelfth International Conference on Learning Representations,
                  {ICLR} 2024, Vienna, Austria, May 7-11, 2024},
  publisher    = {OpenReview.net},
  year         = {2024},
  url          = {https://openreview.net/forum?id=bWcnvZ3qMb},
  bibsource    = {dblp computer science bibliography, https://dblp.org}
}

@inproceedings{yi2023frets,
  series={NeurIPS 2023},
  title={Frequency-domain MLPs are More Effective Learners in Time Series Forecasting},
  url={http://dx.doi.org/10.52202/075280-3349},
  DOI={10.52202/075280-3349},
  booktitle={Advances in Neural Information Processing Systems 36},
  publisher={Neural Information Processing Systems Foundation, Inc. (NeurIPS)},
  author={Yi, Kun and Zhang, Qi and Fan, Wei and Wang, Shoujin and Wang, Pengyang and He, Hui and An, Ning and Lian, Defu and Cao, Longbing and Niu, Zhendong},
  year={2023},
  pages={76656--76679},
  collection={NeurIPS 2023}
}

@inproceedings{piao2024fredformer,
  series={KDD '24},
  title={Fredformer: Frequency Debiased Transformer for Time Series Forecasting},
  url={http://dx.doi.org/10.1145/3637528.3671928},
  DOI={10.1145/3637528.3671928},
  booktitle={Proceedings of the 30th ACM SIGKDD Conference on Knowledge Discovery and Data Mining},
  publisher={ACM},
  author={Piao, Xihao and Chen, Zheng and Murayama, Taichi and Matsubara, Yasuko and Sakurai, Yasushi},
  year={2024},
  month={Aug},
  pages={2400--2410},
  collection={KDD '24}
}

@article{cooley1965algorithm,
  title={An Algorithm for the Machine Calculation of Complex Fourier Series},
  author={Cooley, James W. and Tukey, John W.},
  journal={Mathematics of Computation},
  volume={19},
  number={90},
  pages={297--301},
  year={1965}
}
\end{document}